\pdfoutput=1
\def\ARXIVVERSION{1}
\ifdefined\ARXIVVERSION
  \documentclass[10pt,twocolumn,letterpaper]{article}
  \usepackage[letterpaper,top=0.72in,bottom=0.82in,left=0.68in,right=0.68in,columnsep=0.24in]{geometry}
  \usepackage{newtxtext}
  \usepackage[protrusion=true,expansion=true]{microtype}
  \newenvironment{IEEEkeywords}{\par\smallskip\noindent\textbf{Keywords:}\ }{\par\smallskip}
  \newcommand{\IEEEPARstart}[2]{#1#2}
  \makeatletter
  \def\bstctlcite{\@ifnextchar[{\@bstctlcite}{\@bstctlcite[@auxout]}}
  \def\@bstctlcite[#1]#2{\@bsphack
    \@for\@citeb:=#2\do{%
      \edef\@citeb{\expandafter\@firstofone\@citeb}%
      \if@filesw\immediate\write\csname #1\endcsname{\string\citation{\@citeb}}\fi}%
    \@esphack}
  \makeatother
\else
\fi
\usepackage{amsmath,amssymb}
\ifdefined\ARXIVVERSION
  \usepackage{newtxmath}
\fi
\usepackage{graphicx}
\usepackage[dvipsnames]{xcolor}
\usepackage{booktabs,array}
\usepackage{cite}
\usepackage{stfloats}
\usepackage{placeins}
\usepackage{capt-of} 
\usepackage{currfile}

\definecolor{gainblue}{HTML}{0072B2}
\definecolor{lossorange}{HTML}{D98E00}
\usepackage[hidelinks]{hyperref}
\usepackage{multirow}
\usepackage{siunitx}
\title{AtlasEdit: From Adaptation Knowledge to Sparse Weight Updates}
\ifdefined\ARXIVVERSION
  \author{Dayong Ren\\{\small Nanjing University}
    \and Piaopiao Yu\\{\small Nanjing University of Aeronautics and Astronautics}}
  \date{}
\else
  \author{Dayong Ren and Piaopiao Yu%
    \thanks{Dayong Ren is with Nanjing University.}%
    \thanks{Piaopiao Yu is with Nanjing University of Aeronautics and Astronautics.}}
\fi

\newcommand{\MainCrossModalRows}{%
\multicolumn{12}{l}{\textbf{2D image classification}} \\
\addlinespace[1pt]
\multirow{12}{*}{CIFAR10} & \multirow{6}{*}{ResNet-20} & Gaussian noise & 21.27 & 25.97 & \bfseries +4.70 & {\scriptsize [4.24, 5.14]} & 21.27 & 25.97 & \bfseries +4.70 & -0.39 & 4.06 \\
 &  & Motion blur & 58.32 & 68.76 & \bfseries +10.43 & {\scriptsize [9.74, 11.14]} & 58.32 & 68.76 & \bfseries +10.43 & -0.70 & 2.76 \\
 &  & Contrast & 25.19 & 42.83 & \bfseries +17.64 & {\scriptsize [16.76, 18.52]} & 25.19 & 42.83 & \bfseries +17.64 & -1.16 & 2.84 \\
 &  & Fog & 63.29 & 73.89 & \bfseries +10.59 & {\scriptsize [9.85, 11.31]} & 63.29 & 73.89 & \bfseries +10.59 & -0.82 & 2.76 \\
 &  & Pixelate & 39.78 & 54.17 & \bfseries +14.39 & {\scriptsize [13.66, 15.12]} & 39.78 & 54.17 & \bfseries +14.39 & -1.43 & 2.83 \\
 &  & Elastic transform & 68.08 & 72.54 & \bfseries +4.46 & {\scriptsize [3.89, 5.13]} & 68.08 & 72.54 & \bfseries +4.46 & -1.17 & 2.85 \\
\cmidrule(lr){2-12}
 & \multirow{6}{*}{ViT-Tiny/4} & Gaussian noise & 28.44 & 43.89 & \bfseries +15.44 & {\scriptsize [14.69, 16.21]} & 28.44 & 43.89 & \bfseries +15.44 & -0.11 & 1.66 \\
 &  & Motion blur & 75.79 & 80.36 & \bfseries +4.58 & {\scriptsize [4.04, 5.11]} & 75.79 & 80.36 & \bfseries +4.58 & -0.08 & 1.73 \\
 &  & Contrast & 46.13 & 61.55 & \bfseries +15.41 & {\scriptsize [14.40, 16.43]} & 46.13 & 61.55 & \bfseries +15.41 & -0.51 & 2.01 \\
 &  & Fog & 66.42 & 71.79 & \bfseries +5.36 & {\scriptsize [4.60, 6.12]} & 66.42 & 71.79 & \bfseries +5.36 & -0.67 & 2.14 \\
 &  & Pixelate & 70.26 & 82.47 & \bfseries +12.21 & {\scriptsize [11.47, 12.95]} & 70.26 & 82.47 & \bfseries +12.21 & -1.11 & 2.45 \\
 &  & Elastic transform$^{\dagger}$ & 83.48 & 84.40 & \bfseries +0.92 & {\scriptsize [0.47, 1.37]} & 83.48 & 84.40 & \bfseries +0.92 & -0.45 & 2.04 \\
\midrule
\multicolumn{12}{l}{\textbf{3D point-cloud classification}} \\
\addlinespace[1pt]
\multirow{12}{*}{ModelNet40} & \multirow{4}{*}{PointNet++} & Pose/noise & 40.23 & 69.49 & \bfseries +29.26 & {\scriptsize [27.22, 31.29]} & 36.10 & 63.62 & \bfseries +27.51 & -1.50 & 58.75 \\
 &  & Missing points & 79.16 & 84.53 & \bfseries +5.37 & {\scriptsize [4.16, 6.58]} & 74.79 & 80.49 & \bfseries +5.70 & -0.53 & 47.93 \\
 &  & Added/outlier points & 24.66 & 44.25 & \bfseries +19.58 & {\scriptsize [17.84, 21.32]} & 20.12 & 36.23 & \bfseries +16.11 & -0.34 & 95.14 \\
 &  & Scale distortion & 66.68 & 78.68 & \bfseries +11.99 & {\scriptsize [10.59, 13.44]} & 58.29 & 69.65 & \bfseries +11.36 & -0.29 & 49.80 \\
\cmidrule(lr){2-12}
 & \multirow{4}{*}{PointTransformer} & Pose/noise$^{\dagger}$ & 34.43 & 40.47 & \bfseries +6.04 & {\scriptsize [4.98, 7.16]} & 32.13 & 38.53 & \bfseries +6.41 & 0.00 & 37.26 \\
 &  & Missing points & 79.69 & 83.95 & \bfseries +4.26 & {\scriptsize [3.24, 5.32]} & 74.59 & 78.11 & \bfseries +3.52 & +0.53 & 16.55 \\
 &  & Added/outlier points$^{\dagger}$ & 8.17 & 12.57 & \bfseries +4.40 & {\scriptsize [3.29, 5.51]} & 4.70 & 7.28 & \bfseries +2.58 & +0.05 & 117.30 \\
 &  & Scale distortion$^{\dagger}$ & 62.81 & 63.06 & \bfseries +0.24 & {\scriptsize [-0.05, 0.58]} & 56.99 & 57.58 & \bfseries +0.60 & +0.15 & 110.58 \\
\cmidrule(lr){2-12}
 & \multirow{4}{*}{PointMamba} & Pose/noise & 42.65 & 60.74 & \bfseries +18.09 & {\scriptsize [16.44, 19.83]} & 39.12 & 55.77 & \bfseries +16.65 & -0.39 & 20.98 \\
 &  & Missing points$^{\dagger}$ & 86.61 & 88.30 & \bfseries +1.69 & {\scriptsize [1.02, 2.37]} & 78.80 & 81.59 & \bfseries +2.79 & -0.15 & 21.76 \\
 &  & Added/outlier points & 4.35 & 43.38 & \bfseries +39.02 & {\scriptsize [36.94, 41.15]} & 2.50 & 35.40 & \bfseries +32.90 & -0.15 & 22.03 \\
 &  & Scale distortion & 84.82 & 89.56 & \bfseries +4.74 & {\scriptsize [3.68, 5.80]} & 79.15 & 85.40 & \bfseries +6.25 & -0.58 & 19.78 \\
\midrule
\multirow{12}{*}{\shortstack[l]{ScanObjectNN\\OBJ\_BG}} & \multirow{4}{*}{PointNet++} & Pose/noise & 34.11 & 42.23 & \bfseries +8.12 & {\scriptsize [5.10, 11.14]} & 31.38 & 39.30 & \bfseries +7.92 & +1.39 & 2.70 \\
 &  & Missing points$^{\dagger}$ & 10.67 & 14.15 & \bfseries +3.48 & {\scriptsize [0.70, 6.50]} & 7.63 & 9.92 & \bfseries +2.29 & -0.23 & 2.47 \\
 &  & Added/outlier points & 45.48 & 49.88 & \bfseries +4.41 & {\scriptsize [1.86, 7.19]} & 33.61 & 38.01 & \bfseries +4.40 & +0.46 & 2.68 \\
 &  & Scale distortion$^{\dagger}$ & 45.24 & 45.48 & \bfseries +0.23 & {\scriptsize [-0.70, 1.39]} & 34.72 & 35.83 & \bfseries +1.11 & -0.23 & 2.88 \\
\cmidrule(lr){2-12}
 & \multirow{4}{*}{PointTransformer} & Pose/noise & 32.48 & 34.11 & \bfseries +1.62 & {\scriptsize [-0.93, 4.18]} & 23.85 & 27.65 & \bfseries +3.80 & -3.02 & 13.51 \\
 &  & Missing points & 51.51 & 55.45 & \bfseries +3.94 & {\scriptsize [2.32, 5.80]} & 38.91 & 42.66 & \bfseries +3.76 & -0.46 & 13.27 \\
 &  & Added/outlier points$^{\dagger}$$^{\ddagger}$ & 10.21 & 11.83 & \bfseries +1.62 & {\scriptsize [-1.62, 4.87]} & 6.67 & 9.29 & \bfseries +2.63 & -0.46 & 14.02 \\
 &  & Scale distortion & 22.27 & 28.77 & \bfseries +6.50 & {\scriptsize [3.48, 9.51]} & 16.11 & 20.60 & \bfseries +4.49 & +0.23 & 13.78 \\
\cmidrule(lr){2-12}
 & \multirow{4}{*}{PointMamba} & Pose/noise$^{\dagger}$ & 29.23 & 32.48 & \bfseries +3.25 & {\scriptsize [1.62, 5.10]} & 26.77 & 29.35 & \bfseries +2.58 & 0.00 & 8.21 \\
 &  & Missing points & 67.52 & 79.35 & \bfseries +11.83 & {\scriptsize [7.89, 15.78]} & 56.53 & 74.38 & \bfseries +17.84 & -3.94 & 6.79 \\
 &  & Added/outlier points$^{\dagger}$ & 16.71 & 17.87 & \bfseries +1.16 & {\scriptsize [0.23, 2.32]} & 17.31 & 18.28 & \bfseries +0.97 & 0.00 & 11.72 \\
 &  & Scale distortion$^{\dagger}$ & 38.52 & 39.44 & \bfseries +0.93 & {\scriptsize [0.23, 1.86]} & 31.70 & 33.16 & \bfseries +1.47 & 0.00 & 9.50 \\
}

\newcommand{\MainFullTableTwoRows}{%
\toprule
\multicolumn{3}{c}{\textbf{Evaluation setting}} & \multicolumn{2}{c}{\textbf{Equal-DSL}} & \multicolumn{2}{c}{\textbf{AtlasEdit workflow}} & \multicolumn{2}{c}{\textbf{AtlasEdit $-$ Equal-DSL}} \\
\cmidrule(lr){1-3}\cmidrule(lr){4-5}\cmidrule(lr){6-7}\cmidrule(lr){8-9}
Dataset & Backbone & Shift & Target $\Delta$OA & \shortstack{Clean-query\\$\Delta$OA} & Target $\Delta$OA & \shortstack{Clean-query\\$\Delta$OA} & Difference & 95\% CI \\
\midrule
\multicolumn{9}{l}{\textbf{2D image classification}} \\
\addlinespace[2pt]
\multirow{12}{*}{CIFAR10} & \multirow{6}{*}{ResNet-20} & Gaussian noise & +4.90 & -0.33 & +4.70 & -0.39 & -0.20 & [-0.32, -0.09] \\
 &  & Motion blur & +10.23 & -0.64 & +10.43 & -0.70 & +0.20 & [-0.19, 0.59] \\
 &  & Contrast & +17.84 & -1.21 & +17.64 & -1.16 & -0.20 & [-0.39, -0.02] \\
 &  & Fog & +10.04 & -0.73 & +10.59 & -0.82 & +0.55 & [0.34, 0.78] \\
 &  & Pixelate & +14.31 & -1.42 & +14.39 & -1.43 & +0.08 & [0.01, 0.16] \\
 &  & Elastic transform & +4.50 & -0.97 & +4.46 & -1.17 & -0.04 & [-0.45, 0.36] \\
\cmidrule(lr){2-9}
 & \multirow{6}{*}{ViT-Tiny/4} & Gaussian noise & +21.13 & -0.19 & +15.44 & -0.11 & -5.69 & [-6.23, -5.14] \\
 &  & Motion blur & +2.14 & +0.08 & +4.58 & -0.08 & +2.43 & [2.00, 2.87] \\
 &  & Contrast & +15.83 & -0.54 & +15.41 & -0.51 & -0.41 & [-0.81, -0.02] \\
 &  & Fog & +5.14 & -0.12 & +5.36 & -0.67 & +0.22 & [-0.30, 0.76] \\
 &  & Pixelate & +12.21 & -1.11 & +12.21 & -1.11 & 0.00 & [0.00, 0.00] \\
 &  & Elastic transform\textsuperscript{$\dagger$} & +0.54 & -0.15 & +0.92 & -0.45 & +0.38 & [0.01, 0.76] \\
\midrule
\multicolumn{9}{l}{\textbf{3D point-cloud classification}} \\
\addlinespace[2pt]
\multirow{12}{*}{ModelNet40} & \multirow{4}{*}{PointNet++} & Pose/noise & +29.26 & -1.50 & +29.26 & -1.50 & 0.00 & [0.00, 0.00] \\
 &  & Missing points & +5.51 & -1.11 & +5.37 & -0.53 & -0.15 & [-0.77, 0.44] \\
 &  & Added/outlier points & +19.58 & -0.34 & +19.58 & -0.34 & 0.00 & [0.00, 0.00] \\
 &  & Scale distortion & +7.59 & -0.05 & +11.99 & -0.29 & +4.40 & [3.48, 5.37] \\
\cmidrule(lr){2-9}
 & \multirow{4}{*}{PointTransformer} & Pose/noise\textsuperscript{$\dagger$} & +6.14 & +0.05 & +6.04 & 0.00 & -0.10 & [-0.44, 0.24] \\
 &  & Missing points & +5.22 & +0.68 & +4.26 & +0.53 & -0.97 & [-1.74, -0.19] \\
 &  & Added/outlier points\textsuperscript{$\dagger$} & +3.00 & +0.34 & +4.40 & +0.05 & +1.40 & [0.68, 2.13] \\
 &  & Scale distortion\textsuperscript{$\dagger$} & +0.39 & +0.10 & +0.24 & +0.15 & -0.15 & [-0.39, 0.10] \\
\cmidrule(lr){2-9}
 & \multirow{4}{*}{PointMamba} & Pose/noise & 0.00\textsuperscript{$\ast$} & 0.00\textsuperscript{$\ast$} & +18.09 & -0.39 & +18.09 & [16.39, 19.78] \\
 &  & Missing points\textsuperscript{$\dagger$} & +1.31 & -0.10 & +1.69 & -0.15 & +0.39 & [0.05, 0.77] \\
 &  & Added/outlier points & +21.91 & -0.05 & +39.02 & -0.15 & +17.12 & [15.38, 18.86] \\
 &  & Scale distortion & +4.55 & -1.31 & +4.74 & -0.58 & +0.19 & [-0.58, 0.97] \\
\midrule
\multirow{12}{*}{ScanObjectNN} & \multirow{4}{*}{PointNet++} & Pose/noise & +8.12 & +1.39 & +8.12 & +1.39 & 0.00 & [-1.39, 1.39] \\
 &  & Missing points\textsuperscript{$\dagger$} & 0.00\textsuperscript{$\ast$} & 0.00\textsuperscript{$\ast$} & +3.48 & -0.23 & +3.48 & [0.70, 6.50] \\
 &  & Added/outlier points & +4.41 & 0.00 & +4.41 & +0.46 & 0.00 & [0.00, 0.00] \\
 &  & Scale distortion\textsuperscript{$\dagger$} & +0.23 & -0.46 & +0.23 & -0.23 & 0.00 & [-0.70, 0.70] \\
\cmidrule(lr){2-9}
 & \multirow{4}{*}{PointTransformer} & Pose/noise & +1.86 & -2.78 & +1.62 & -3.02 & -0.23 & [-0.70, 0.00] \\
 &  & Missing points & +5.57 & -0.93 & +3.94 & -0.46 & -1.62 & [-3.25, -0.23] \\
 &  & Added/outlier points\textsuperscript{$\dagger$} & 0.00 & -0.70 & +1.62\textsuperscript{$\ddagger$} & -0.46 & +1.62 & [-1.62, 4.87] \\
 &  & Scale distortion & +7.66 & +0.70 & +6.50 & +0.23 & -1.16 & [-2.78, 0.23] \\
\cmidrule(lr){2-9}
 & \multirow{4}{*}{PointMamba} & Pose/noise\textsuperscript{$\dagger$} & +2.09 & 0.00 & +3.25 & 0.00 & +1.16 & [0.23, 2.32] \\
 &  & Missing points & +11.83 & -4.41 & +11.83 & -3.94 & 0.00 & [-2.32, 2.32] \\
 &  & Added/outlier points\textsuperscript{$\dagger$} & +1.16 & 0.00 & +1.16 & 0.00 & 0.00 & [0.00, 0.00] \\
 &  & Scale distortion\textsuperscript{$\dagger$} & +0.93 & 0.00 & +0.93 & 0.00 & 0.00 & [0.00, 0.00] \\
\bottomrule
}

\newcommand{\MainConfirmationBaselineRows}{%
Full fine-tuning & All parameters & 272,474 & 181,419 & 6.78 & +6.26 & [5.94, 6.60] & -0.48 \\
\midrule
Head & Classifier head & 650 & 650 & 6.49 & +4.43 & [4.12, 4.75] & -0.94 \\
BitFit~\cite{bitfit} & Biases & 794 & 792 & 7.13 & +8.65 & [8.24, 9.06] & -1.28 \\
BN affine & BN scale/bias & 1,568 & 1,564 & 6.88 & +9.51 & [9.10, 9.93] & -1.21 \\
Global gradient & $K$ + gradient rank & 2,725 & 2,725 & 6.91 & +12.70 & [12.23, 13.18] & -1.25 \\
Global GW & $K$ + GW rank & 2,725 & 2,725 & 7.15 & +10.23 & [9.79, 10.67] & -1.07 \\
\midrule
LoRA~\cite{lora} & Conv/linear, $r=4$ & 26,196 & 270,840 & 10.57 & +10.28 & [9.85, 10.72] & -1.06 \\
DoRA~\cite{dora} & Conv/linear, $r=4$ & 26,990 & 270,847 & 14.63 & +10.54 & [10.07, 10.98] & -1.39 \\
FourierFT~\cite{fourierft} & Conv/linear, 1\% coeffs. & 2,724 & 270,896 & 11.13 & +8.99 & [8.57, 9.41] & -0.85 \\
\midrule
\textbf{AtlasEdit (ours)} & $K$ + regional program & 2,725 & 2,725 & 7.43 & +9.82 & [9.38, 10.27] & -1.14 \\
}

\begin{document}
\bstctlcite{atlas-reference-style}
\maketitle

\begin{abstract}
Data-driven training equips specialized visual models to perform tasks,
while much knowledge about environmental change and how to respond remains
expressed in natural language.
Language models can draw on this knowledge to propose adaptation strategies,
but high-level strategies do not directly specify changes to a model's
numerical parameters.
We introduce AtlasEdit, which connects language-based planning with
data-driven adaptation through explicit regional edit programs.
A support-only Weight Atlas summarizes model diagnostics to ground planning
in local evidence.
A language model proposes regional edit quotas and weight-selection rules,
and numerical optimization uses labeled target examples to realize these
plans as sparse weight patches.
Target validation and source-retention screening determine patch deployment.
The adapted model runs independently of the language model at inference.
We evaluate 36 corruption conditions and eight cross-domain settings in 2D
image and 3D point-cloud classification. Under shared screening across the
eight ImageNet-R and PointDA-10 transfers, AtlasEdit improves mean target
accuracy by 8.09 percentage points, compared with 6.61 for FourierFT, the
strongest evaluated baseline on this measure.
In one synthetic-to-real transfer, AtlasEdit deploys a patch to a GPU-resident
model $56$--$162\times$ faster than four baselines with accepted updates.
The same interface produces patches that pass screening and improve target
accuracy with both a proprietary GPT planner and an open-weight DeepSeek
planner.
AtlasEdit provides an executable, testable path from language-based adaptation
knowledge to specialized-model updates.
\end{abstract}


\begin{figure}[!t]
  \centering
  \includegraphics[width=\columnwidth]{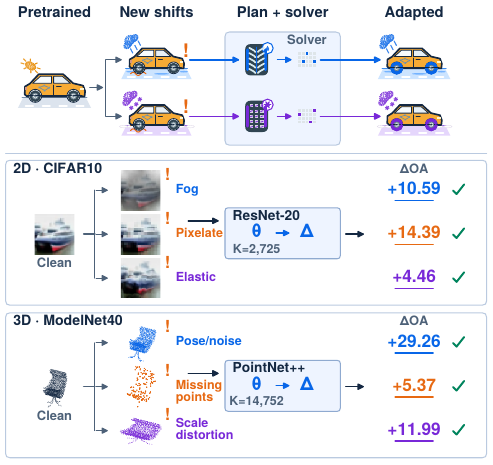}
  \caption{\textbf{From adaptation knowledge to sparse weight updates.}
  \emph{Top:} Weather knowledge can motivate a tire change; fitting and
  testing determine whether it works on a particular vehicle. Analogously,
  the language planner proposes a regional edit program. A numerical solver
  realizes it as a patch $\Delta$ using local data. After target validation
  and source screening, the adapted model $\theta+\Delta$ runs independently,
  with at most $K$ changed weights.
  \emph{Bottom:} Real 2D and 3D query examples illustrate condition-specific
  edits. Colors and vertical order match shifts to OA gains in percentage
  points. Exclamation marks flag shifts. Checks indicate positive
  point-estimate gains. Weather is schematic.
  Full results and clean-query retention are in Tab.~\ref{tab:crossmodal}.}
  \label{fig:teasermap}
\end{figure}

\section{Introduction}

\IEEEPARstart{A}{visual} model can learn to recognize objects without acquiring an explicit
strategy for changing itself when observation conditions change. Images
become blurred, point clouds lose points, and object geometry is distorted;
the recognition task remains the same, but a pretrained model's accuracy
can deteriorate sharply~\cite{cifar10c}.
An engineer confronting these failures brings another kind of knowledge:
which cues the environment may disrupt, which computational stages might
compensate, and which existing behaviors should be preserved. Such adaptation
knowledge can be expressed in architectural descriptions, technical writing,
and natural-language reasoning. How can this knowledge participate in the
changes made to a particular trained model?
Figure~\ref{fig:teasermap} makes the distinction concrete. A car already has
the ability to move, yet rain or snow may call for different tires.
Knowledge of the conditions can motivate a change; fitting, tuning, and
testing establish whether it works on that vehicle. Afterward, the adjustment
remains with the car. We seek the analogous cooperation for visual models:
high-level knowledge helps propose an adaptation, local evidence determines
its realization, and the adapted model continues to execute its task
independently.

The difficulty lies between proposing a strategy and realizing a useful
weight update. A language model may suggest prioritizing local geometry,
feature aggregation, or the classifier based on architectural context and
model diagnostics. These hypotheses do not specify which of millions of
parameters should change, by how much, or with what effect on retained
behavior. Local gradients supply numerical feedback, but a global ranking
implicitly couples regional allocation to a single ordering of coordinates.
An explicit program exposes these allocation and selection decisions as
executable, testable choices. This motivates our central question:
\emph{How can language-expressed adaptation knowledge and local model evidence
jointly guide effective, constrained weight changes?}

Existing work provides important ingredients. Test-time adaptation uses
objectives such as prediction-entropy minimization~\cite{tent} and masked
point-cloud reconstruction~\cite{mate}. Sparse and parameter-efficient tuning
constrain updates through learned differences~\cite{diffpruning},
gradient- or Fisher-selected subsets~\cite{childtuning,fishmask}, and low-rank
parameterizations~\cite{lora,dora}. Recent weight-space programming also
explores language-generated update programs and the discovery and validation
of persistent model interventions~\cite{weightloop2026,wspscope2026}.
We study an explicit regional interface that turns adaptation hypotheses
into a bounded editing scope. Numerical optimization fits candidate updates
using labeled target support. A held-out validation set guides the choice
of regional program and the update strength used for deployment.

We introduce \textbf{AtlasEdit} to implement this interface
(Fig.~\ref{fig:overview}). A support-only Weight Atlas summarizes architecture,
prediction errors, and weight/gradient statistics, grounding language-based
planning in the state of the model being adapted. The planner specifies
regional edit quotas and within-region ranking rules. A deterministic compiler
turns these decisions into exactly $K$ editable coordinates; a shared solver
uses labeled target examples and retention references to learn their updates.
The corruption experiments use paired clean references, while the cross-domain
study uses unpaired source references. Target validation and a
separate source-anchor criterion select the program and update strength,
retaining the base model when no candidate qualifies. The accepted patch
changes at most $K$ weights, preserves the inference graph, and requires no
language model at inference. Each proposal can thus be implemented, tested,
and either retained or rejected.

We evaluate this route from planning to adaptation across 36 corruption
conditions in 2D image and 3D point-cloud classification, covering
CIFAR10~\cite{cifar10,cifar10c}, ModelNet40~\cite{modelnet}, and ScanObjectNN
OBJ\_BG~\cite{scanobjectnn} (Table~\ref{tab:crossmodal}).
A separate cross-domain study transfers ImageNet-1K models to
ImageNet-R~\cite{imagenetr} and ModelNet-10 models to the ShapeNet-10 and
ScanNet-10 domains of PointDA-10~\cite{pointdan}.
Across eight transfers under shared screening, AtlasEdit gains 8.09
percentage points in mean target overall accuracy (OA), 1.48 points above
FourierFT, the strongest evaluated baseline on mean target gain
(Table~\ref{tab:cross-domain-confirmation}). In the ModelNet-10 to ScanNet-10
transfer with PointTransformer, its patch deploys in 8.80 ms on a
GPU-resident model and yields a higher target gain than the existing methods
evaluated in that setting.

Interventions on program fields and fitted patches trace how the proposed
adaptation changes predictions. In the PointNet++ scale-distortion case,
joint quota--ranker choice adds 4.64 points over capacity-proportional quotas
with gradient--weight ranking. The selected patch corrects 255 query errors
and introduces seven. The head contains roughly 69\% of the changed weights,
while reverting SA3 causes the largest regional loss. The program exposes
the allocation decisions before fitting, and the fitted patch lets us
measure how each region contributes to the final prediction changes.

Our contributions are threefold: a regional quota--ranker representation
that makes language-based adaptation hypotheses actionable under a fixed
coordinate budget; an execution and selection workflow that combines local
numerical learning with reversible, independently deployable patches; and a
controlled empirical study connecting planning choices to weight changes,
prediction repair, and retention. Together, they establish a route
by which knowledge expressed outside a specialized model can guide how that
model changes itself.

\section{Related Work}

\paragraph{Visual adaptation under distribution shift.}
Adaptation methods turn observations from a changed environment into a
learning signal. Test-time training uses an auxiliary self-supervised
task~\cite{ttt}, whereas TENT minimizes prediction entropy through
normalization parameters~\cite{tent}. SHOT adapts source representations
with a fixed classifier using information maximization and
pseudo-labels~\cite{shot}. CoTTA combines teacher averaging with stochastic
restoration~\cite{cotta}; EATA filters adaptation samples and regularizes
important parameters~\cite{eata}; SAR introduces reliability filtering and
sharpness-aware optimization~\cite{sar}. MEMO minimizes marginal prediction
entropy over augmentations of a test sample~\cite{memo}. These approaches
obtain adaptation signals in different ways and use distinct mechanisms to
control model drift at test time.

Point-cloud adaptation additionally exploits geometric structure. MATE
uses masked reconstruction~\cite{mate}, sampling-variation adaptation
averages weights fitted to different sampling variants of a point
cloud~\cite{svwa,spikingpointnet,pointattention,zigzagpointmamba,mind},
and GSDTTA couples graph-spectral point shifts with model
self-training~\cite{gsdtta}. PC-Adapter introduces topology-aware adapters
and rectified pseudo-labels for unsupervised domain adaptation~\cite{pcadapter},
while LoTT-PC combines low-rank modulation with masked feature
alignment~\cite{lottpc}. AtlasEdit addresses a complementary question:
given local adaptation evidence, how should external knowledge guide the
allocation of a limited weight-edit budget? Our protocol uses labeled target
support and retention references---paired clean examples for corruption
experiments and unpaired source examples for cross-domain confirmation.
These unlabeled-target methods therefore provide methodological context,
not supervision-matched baselines.

\paragraph{Sparse and parameter-efficient adaptation.}
Sparse fine-tuning already makes selective changes to existing parameters.
Diff Pruning learns sparse task differences~\cite{diffpruning}, BitFit
restricts updates to biases~\cite{bitfit}, Child-Tuning masks gradients
outside a selected subnetwork~\cite{childtuning}, and FISH uses Fisher
information to choose a fixed sparse mask~\cite{fishmask}. Particularly
close to our selection problem, CLIP-AST uses optimizer-derived importance
scores to select parameter tensors within transformer layers and adds
self-consistency regularization~\cite{clipast2025}. AtlasEdit makes regional
quotas and within-region rankers explicit, separately intervenable program
fields, allowing both allocation and ranking to vary across candidate
programs. Language and numerical planners can propose alternative programs
through this same interface.

Other parameter-efficient methods compress the update representation.
Adapters insert small trainable modules~\cite{houlsby}, AdaptFormer adds
parallel bottleneck branches to vision transformers~\cite{adaptformer},
and visual prompt tuning learns additional input tokens~\cite{vpt}.
LoRA learns low-rank updates~\cite{lora}; AdaLoRA allocates rank budgets
adaptively~\cite{adalora}; DoRA separates weight magnitude and
direction~\cite{dora}; VeRA shares frozen random projections and learns
scaling vectors~\cite{vera}. FourierFT learns spectral
coefficients~\cite{fourierft}; S$^2$FT rearranges a pre-estimated update to
concentrate its spectrum before optimizing selected coefficients~\cite{s2ft2026}.
Sparse Optimization instead maintains sparse gradient and moment supports
during few-shot adaptation~\cite{so2025}, while SSF learns feature scaling and
shifting that can be merged for inference~\cite{ssf}. Such methods can be
compact and independently deployable, but a compact parameterization need
not yield a sparse change in the original weight coordinates. AtlasEdit
directly bounds that coordinate footprint. A unified visual PEFT study
also shows the importance of tuning protocols and preserving pretrained
robustness under distribution shift~\cite{visualpeft2025}. Accordingly,
our planner comparisons share the solver and selection protocol, while
adaptation baselines are evaluated for target improvement and source
retention.

\paragraph{Language-conditioned visual recognition.}
CLIP connects visual representations to natural-language
supervision~\cite{clip}. CoOp learns continuous textual
contexts~\cite{coop}, CoCoOp conditions those contexts on individual
images~\cite{cocoop}, and MaPLe couples prompts across the visual and
language branches~\cite{maple}. These methods exploit a pretrained
vision--language interface to specify or adapt recognition. AtlasEdit uses
language at a different level: it describes how a specialized model should
be allowed to change. The receiving image or point-cloud model need not
have a text encoder or an aligned vision--language embedding space.
Language produces an adaptation policy, while local numerical learning
realizes its effect in the receiving model's weights.

\paragraph{Conditional parameter generation.}
HyperNetworks learn networks that generate another network's
weights~\cite{hypernetworks}. Language-guided meta-learning with
classifier(-free) diffusion guidance generates task-specific parameters
through a learned latent hypernetwork~\cite{hyperldm}. HyperTuning learns
to generate parameter-efficient adaptations from few-shot
examples~\cite{hypertuning}, and HyperCLIP uses textual conditioning to
generate parameters of a visual encoder~\cite{hyperclip}. These works are
direct precedents for conditioning model parameters on high-level task
information. AtlasEdit introduces a different intermediate object: a
discrete regional program, not generated parameter values. It does not
train a task-specific hypernetwork to predict updates. Instead, the program
specifies the permitted locations and selection rules, and a shared
gradient-based solver fits the values to local evidence. This separation
lets us test a planning hypothesis without changing the numerical learner.

\paragraph{Model editing and weight composition.}
Model editing seeks targeted behavioral changes while preserving unrelated
capabilities. Knowledge Neurons studies factual associations in
transformer neurons~\cite{knowledgeneurons}; ROME and MEMIT modify
feed-forward parameters to revise individual or batched
facts~\cite{rome,memit}. MEND learns transformations of editing
gradients~\cite{mend}, while MALMEN aggregates hypernetwork-produced edits
through a least-squares formulation~\cite{malmen}. AlphaEdit projects
updates into a preservation-oriented null space~\cite{alphaedit}.
Other designs change how edits are stored and accessed: SERAC uses an
external edit memory and a counterfactual model~\cite{serac}, whereas WISE
separates main and side parametric memories with routing~\cite{wise}.
AtlasEdit shares the concern for locality and retention, but targets
recognition under distribution shift with unchanged categories rather than
fact replacement. Its source-anchor gate screens candidate patches
empirically; it is not a guarantee that source performance cannot decrease.
Weight composition offers another route to changing behavior. Task
arithmetic combines fine-tuning differences~\cite{taskarithmetic}, model
soups average fine-tuned checkpoints~\cite{modelsoups}, and Git Re-Basin
aligns permutation symmetries before merging models~\cite{gitrebasin}.
AtlasEdit instead constructs a sparse patch for one receiving model from
its own support evidence, without requiring a collection of task-specific
checkpoints. The program and compiled mask expose which regions are
assigned editing capacity before the update values are learned.

\paragraph{Weight-space programming.}
Recent work moves language-based reasoning into the construction of model
parameters. WeightLoop generates reusable update programs that estimate
corrections from experimental feedback, validate them, and save accepted
changes in the original model~\cite{weightloop2026}. A systematic study of
weight-space programming investigates localized edits, cross-task transfer,
and trajectories that retain the original model when candidates cannot be
validated~\cite{wspscope2026}. Interpretable weight-space programming builds
model computations and weights explicitly in code~\cite{iwsp2026}, while
medical-imaging WSP tests direct language-generated CNN weights without
image-based training~\cite{medicalwsp2026}. Thus, language-guided weight
changes, validation, and independent deployment already have precedents.
AtlasEdit's distinctive design is a constrained regional interface for
visual adaptation: language proposes quota--ranker programs, a deterministic
compiler enforces a fixed coordinate budget, and local optimization supplies
the numerical update. The resulting interface makes regional allocation
programmable and uses local data to fit the update values within the
compiled scope.

Together, these connections locate our contribution at the interface between
adaptation knowledge and numerical learning. The explicit program connects
support evidence to an editable mask, a fitted patch, and a deployment
decision. Because the same interface accepts language and numerical
planners, it supports controlled tests of conditional allocation,
independent interventions on program fields, and an auditable path from
planning decisions to prediction changes.

\section{AtlasEdit}

\begin{figure}[t]
\centering
\includegraphics[width=\columnwidth]{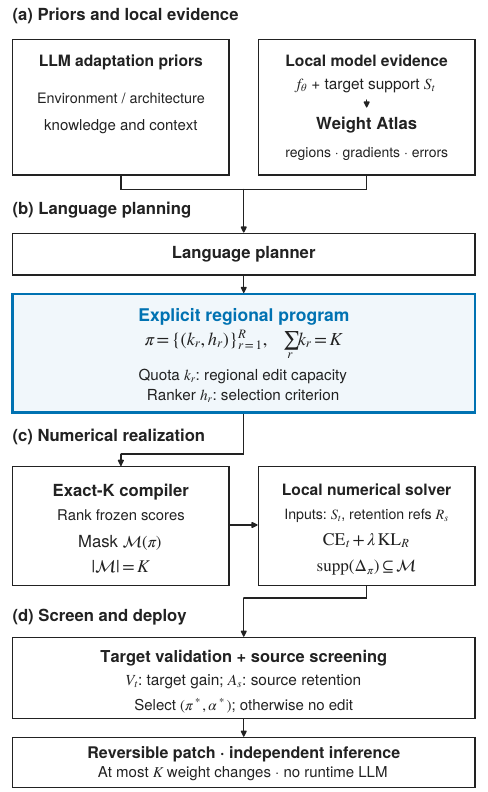}
\caption{
\textbf{From adaptation hypotheses to deployable weight changes.}
\textbf{(a)} Language-model adaptation priors and local model evidence
provide complementary inputs to planning.
\textbf{(b)} An explicit regional program specifies editable capacity
$k_r$ and coordinate-selection rules $h_r$, not replacement weight values.
\textbf{(c)} The compiler maps the program and frozen scores to exactly
$K$ editable coordinates; the numerical solver fits their updates using
target support $S_t$ and retention references $R_s$.
\textbf{(d)} Target validation $V_t$ and source screening $A_s$ determine
which program and strength to deploy.
The accepted patch changes at most $K$ weights and requires no language
model at inference; if no candidate qualifies, the base model is retained.
}
\label{fig:overview}
\end{figure}

Knowing which computation might need to adapt does not determine how its
weights should change. AtlasEdit connects these levels by treating a
language-based adaptation hypothesis as a constraint on local learning.
The language model brings priors about environmental changes and
architectural roles; model diagnostics reveal the receiving model's errors
and numerical sensitivities. Together, they inform a regional program
that allocates editable capacity and specifies how to select coordinates.
A numerical solver realizes the proposal, and validation determines
whether its realized effect warrants deployment (Fig.~\ref{fig:overview}).
Given a pretrained classifier $f_\theta$, labeled target support
$S_t=\{(x_i^t,y_i)\}_{i=1}^{n}$, and retention references
$R_s=\{x_j^s\}_{j=1}^{m}$, we seek an adaptation patch that changes at
most $K$ scalar weights. The references are paired clean inputs in the
corruption experiments and unpaired source inputs in the cross-domain
experiments. We distinguish three objects: a program $\pi$ specifies the
editing policy, its compiled mask $\mathcal M(\pi)$ identifies the
permitted coordinates, and a patch $\Delta_\pi$ supplies their numerical
updates. This separation makes planning choices testable under a shared
compiler, optimizer, and deployment rule.

\subsection{Grounding Planning in Model Evidence}
\label{sec:atlas-evidence}

\paragraph{Regions as a language--parameter interface.}
An adaptation hypothesis may concern local feature extraction, feature
aggregation, or classification, but the optimizer acts on scalar weights.
Stage~(a) bridges this mismatch with a Weight Atlas: a structural description
of the model paired with its local numerical evidence.
We partition coordinates into disjoint architectural regions
$\{\mathcal I_r\}_{r=1}^{R}$. For example, PointNet++ uses SA1, SA2, SA3,
and the head; ResNet-20 uses stem+stage~1, stage~2, stage~3, and the head.
These declared module boundaries provide both a functional vocabulary for
planning and an exact address space for execution. They remain fixed
across candidates; programs change the allocation of editing capacity,
not the definition of a region.

\paragraph{Diagnosing the receiving model.}
Architecture alone does not reveal how a particular trained model responds
to the target condition. At the base weights, we therefore compute the mean
target-support gradient
\begin{equation}
g=\nabla_\theta\frac{1}{n}\sum_{i=1}^{n}
\operatorname{CE}(f_\theta(x_i^t),y_i).
\label{eq:atlas-gradient}
\end{equation}
The Atlas summarizes regional capacities, weight and gradient statistics,
and prediction behavior, with diagnostic detail depending on the protocol.
In the paired-corruption protocol, the detailed Atlas records tensor names,
shapes, norms, and upper-tail gradient--weight (GW) statistics.
Regional summaries also count membership in the global top-$K$ GW set,
using the scores defined in Eq.~\ref{eq:scores}.
Target-support accuracy, negative log-likelihood (NLL), class confusions,
and corresponding clean-support diagnostics describe observed failure patterns.
These observations ground a proposed strategy in the receiving model,
without prescribing a unique strategy or identifying individual weights
with human-readable concepts. We compute the coordinate scores before
candidate fitting, and the compiler uses those fixed scores for every
program in the portfolio.

\subsection{From Adaptation Hypotheses to Programs}
\label{sec:regional-program}

In stage~(b), the language planner combines adaptation priors with the
declared task and architecture context and the Weight Atlas. Its output
must say where learning is permitted, rather than merely recommend that
the model ``adapt its features.'' We express this proposal as
\begin{equation}
\begin{gathered}
\pi=\{(k_r,h_r)\}_{r=1}^{R},\qquad \sum_{r=1}^{R}k_r=K,\\
k_r\in\{0,\ldots,|\mathcal I_r|\}.
\end{gathered}
\label{eq:program}
\end{equation}
The integer quota $k_r$ specifies how much editing capacity region $r$
receives, while $h_r$ selects gradient (G), gradient--weight (GW),
magnitude (M), or fixed-random (R) ranking within that region.
Quota and ranker separate two decisions: how much capacity to allocate
to a computation, and which numerical criterion should identify its
editable coordinates. Neither specifies update values. Both can be
intervened on independently, making a planning hypothesis executable
and its consequences measurable.

\paragraph{A concrete planning choice.}
For the ModelNet40 pose/noise condition, one frozen candidate prioritizes
local geometry through SA1/SA2/SA3/head quotas
$(6144,5120,2976,512)$ and rankers $(\mathrm G,\mathrm G,\mathrm{GW},\mathrm{GW})$.
A competing candidate proposes compensation through later computations,
using $(1024,3072,8192,2464)$ and
$(\mathrm M,\mathrm{GW},\mathrm{GW},\mathrm G)$.
Both spend the same $K=14{,}752$ coordinates but expose different
adaptation hypotheses to the same solver. These are prospective proposals,
not explanations assigned after observing query performance;
capacity alone does not establish a region's causal contribution.

\paragraph{Generating proposals.}
The default protocol requests three legal candidates, each with a
prospective rationale, from the Atlas, context, budget, capacities, and
allowed rankers. In the paired-corruption protocol, planner prompts exclude
validation, source-anchor, solved-candidate, and query outcomes.
For the original eight cross-domain settings, we specified regional priors
and ranker choices in a GPT-6 research session. A deterministic constructor
produced capacity-capped integer quotas for three programs using a domain-
and architecture-specific prior, the same prior reweighted by the square
root of normalized target-support GW saliency, and a fixed prior emphasizing
the late and head regions. It paired the quotas with the specified rankers
and froze all three programs before fitting and validation. Numerical
generators use the same interface, compiler, solver, and selector.

\subsection{Realizing Programs as Sparse Weight Updates}
\label{sec:sparse-execution}

\paragraph{From policy to coordinates.}
Stage~(c) gives a program a precise numerical meaning.
For coordinate $j$, the fixed scores used by G, M, and GW are
\begin{align}
s_{\mathrm G}(j)&=|g_j|,
&
s_{\mathrm M}(j)&=|\theta_j|,
\nonumber\\
s_{\mathrm{GW}}(j)&=|g_j|(|\theta_j|+m_j),
\label{eq:scores}
\end{align}
where $m_j=\max(\operatorname{median}|W(j)|,10^{-8})$ and
$W(j)$ is the parameter tensor containing coordinate $j$.
For R, a program- and region-specific seed defines a fixed random
permutation, represented by descending scores $s_{\mathrm R}(j;\pi,r)$.
The compiler checks allowed rankers, integer quotas, regional capacities,
and the total budget, then constructs
\begin{equation}
\mathcal M(\pi)=
\bigcup_{r=1}^{R}
\operatorname{TopK}_{j\in\mathcal I_r}(s_{h_r}(j;\pi,r),k_r).
\label{eq:mask}
\end{equation}
Here $\operatorname{TopK}$ returns indices. For G, M, and GW,
$s_h(j;\pi,r)=s_h(j)$ as defined in Eq.~\ref{eq:scores}.
The compiler breaks score ties by lower global index.
Disjoint regions and valid quotas ensure $|\mathcal M(\pi)|=K$.
Invalid programs are rejected before fitting. For a shared G, M, or GW
score and the same tie-breaking rule, global top-$K$ ranking is recovered
by assigning each region exactly its share of that global set.
The regional interface retains global ranking as a special case,
while allowing capacity and selection criteria to vary across regions.

\paragraph{Masked numerical optimization.}
The program determines the feasible update space; local examples determine
the update values. Starting from the same base model, each program produces
a patch $\Delta_\pi$ by minimizing
\begin{equation}
\begin{aligned}
\mathcal L(\Delta)={}&\frac{1}{n}\sum_{i=1}^{n}
\operatorname{CE}(f_{\theta+\Delta}(x_i^t),y_i)\\
&+\frac{\lambda}{m}\sum_{j=1}^{m}\operatorname{KL}\bigl(
f_\theta(x_j^s)\Vert f_{\theta+\Delta}(x_j^s)\bigr),
\end{aligned}
\label{eq:solver}
\end{equation}
subject to $\operatorname{supp}(\Delta)\subseteq\mathcal M(\pi)$.
Here $f$ denotes the predicted class distribution.
The target cross-entropy supplies adaptation feedback; the reference KL
term discourages departures from the base model's source behavior.
This objective does not require paired target and reference examples.
Unlike the frozen gradient used for coordinate ranking, optimization
gradients are recomputed throughout fitting.
Gradients are masked before each optimizer step, and coordinates outside
$\mathcal M(\pi)$ are restored to their base values afterward.
Evaluation mode keeps BatchNorm buffers fixed.
Within matched comparisons, candidates share the base initialization,
minibatch order, augmentation streams, and solver settings. For each
candidate, the compiled mask constrains the editable coordinates, and
the solver fits their values using the labeled target examples and
reference predictions available for the receiving model.

\subsection{Validating and Deploying Adaptation}
\label{sec:patch-selection}

An executable hypothesis is not yet a deployable improvement.
Stage~(d) evaluates solved programs using target validation $V_t$, held
out from patch fitting, and a clean/source screening set $A_s$.
These symbols denote data roles, not universally disjoint sets.
In the corruption protocols, $A_s$ lies outside optimization support
but may contain clean counterparts of target-validation objects.
In the cross-domain protocols, the examples in $R_s$ are reused for
$A_s$; this screening is not an independent source holdout, and a
separate source query set measures final retention.
By default, we evaluate $\theta+\alpha\Delta_\pi$ at
$\alpha\in\{0,0.25,0.5,0.75,1\}$ and require a strict increase over the base
model's target-validation correct count. Section~\ref{sec:experimental-setup}
describes the expanded corruption settings. All nonzero candidates face
the same source gate, which requires a one-sided paired-bootstrap 95\%
upper bound of at most 1 pp on accuracy loss over the source anchors.
Let $\mathcal E$ contain the eligible nonzero program--strength pairs.
When $\mathcal E\ne\varnothing$, we select $(\pi^*,\alpha^*)$ by the highest
validation correct count and then by the lowest NLL. The frozen protocol
resolves remaining ties. Equation~\eqref{eq:final-patch} gives the deployed
weights in both cases.
\begin{equation}
\begin{gathered}
\theta'=
\begin{cases}
\theta+\alpha^*\Delta_{\pi^*}, & \mathcal E\ne\varnothing,\\
\theta, & \mathcal E=\varnothing,
\end{cases}\\
\|\theta'-\theta\|_0\leq K.
\end{gathered}
\label{eq:final-patch}
\end{equation}
Within each run, query metrics are excluded from candidate selection.
Selection tests the realized update, rather than treating the planner's
rationale as evidence of success.
The mask permits exactly $K$ editable coordinates, but at most $K$
weights change. The patch stores indexed replacement values without
altering the inference graph; removing it restores the base model.
The language model participates during adaptation, while the specialized
model executes inference on its own.

\section{Experiments}

We compare AtlasEdit with existing adaptation methods on cross-domain
transfers, then measure its gains across image and point-cloud corruptions.
Ablations and interventions examine how the regional programs guide edits
and how those edits affect predictions. We also compare the size of deployed
updates and the cost of applying them to a resident model.

\subsection{Evaluation Setup}
\label{sec:experimental-setup}

\begin{table*}[!b]
\centering
\scriptsize
\setlength{\tabcolsep}{1.4pt}
\renewcommand{\arraystretch}{1.04}
\caption{\textbf{Comparison with existing methods on cross-domain adaptation.}
All methods use the same labeled support, target validation, and source-retention
screening rule, including a 1-pp upper-confidence limit on source-anchor loss.
The unchanged model is the zero reference. Method columns report target
$\Delta$OA in percentage points. The AtlasEdit block additionally reports
target $\Delta$mAcc and source-query $\Delta$OA. Bold marks the largest target
$\Delta$OA in each nontrivial row. The macro row weights all eight conditions
equally. The final row counts accepted nonzero edits.
$0.00^{\ast}$ denotes a base-model fallback ($\alpha=0$), with zero metric
change in both domains.}
\label{tab:cross-domain-confirmation}
\begin{tabular*}{\textwidth}{@{\extracolsep{\fill}}lllrrrrrr@{\hspace{3pt}}rrr@{}}
\toprule
\multicolumn{3}{c}{Transfer setting} &
\multicolumn{6}{c}{External baselines: target $\Delta$OA (pp)} &
\multicolumn{3}{c}{AtlasEdit (pp)} \\
\cmidrule(lr){1-3}\cmidrule(lr){4-9}\cmidrule(lr){10-12}
Source domain & Target domain & Backbone & LoRA~\cite{lora} & DoRA~\cite{dora} &
FourierFT~\cite{fourierft} & SO~\cite{so2025} & S$^2$FT~\cite{s2ft2026} & Full FT &
$\Delta$OA & $\Delta$mAcc & Source $\Delta$OA \\
\midrule
\multirow{2}{*}{ImageNet-1K}
 & ImageNet-R & ResNet-50 & +9.53 & +9.61 & \textbf{+18.76} & 0.00\textsuperscript{$\ast$} & +9.85 & 0.00\textsuperscript{$\ast$} & +10.11 & +10.12 & -0.19 \\
 & ImageNet-R & ViT-B/16  & \textbf{+28.51} & +16.70 & +22.35 & 0.00\textsuperscript{$\ast$} & +25.02 & 0.00\textsuperscript{$\ast$} & +24.90 & +24.79 & -1.32 \\
\midrule
\multirow{6}{*}{ModelNet-10}
 & ShapeNet-10 & PointNet++       & 0.00\textsuperscript{$\ast$} & 0.00\textsuperscript{$\ast$} & 0.00\textsuperscript{$\ast$} & 0.00\textsuperscript{$\ast$} & 0.00\textsuperscript{$\ast$} & \textbf{+7.62} & 0.00\textsuperscript{$\ast$} & 0.00\textsuperscript{$\ast$} & 0.00\textsuperscript{$\ast$} \\
 & ShapeNet-10 & PointTransformer & 0.00\textsuperscript{$\ast$} & 0.00\textsuperscript{$\ast$} & 0.00\textsuperscript{$\ast$} & 0.00\textsuperscript{$\ast$} & 0.00\textsuperscript{$\ast$} & \textbf{+25.72} & +13.08 & +9.42 & -2.25 \\
 & ShapeNet-10 & PointMamba       & +3.37 & 0.00\textsuperscript{$\ast$} & +6.02 & 0.00\textsuperscript{$\ast$} & 0.00\textsuperscript{$\ast$} & 0.00\textsuperscript{$\ast$} & \textbf{+8.91} & +3.84 & -0.53 \\
 & ScanNet-10 & PointNet++        & 0.00\textsuperscript{$\ast$} & 0.00\textsuperscript{$\ast$} & 0.00\textsuperscript{$\ast$} & 0.00\textsuperscript{$\ast$} & 0.00\textsuperscript{$\ast$} & 0.00\textsuperscript{$\ast$} & 0.00\textsuperscript{$\ast$} & 0.00\textsuperscript{$\ast$} & 0.00\textsuperscript{$\ast$} \\
 & ScanNet-10 & PointTransformer  & +0.23 & +0.28 & +1.07 & 0.00\textsuperscript{$\ast$} & +1.07 & +1.70 & \textbf{+3.73} & +0.41 & -1.59 \\
 & ScanNet-10 & PointMamba        & 0.00\textsuperscript{$\ast$} & 0.00\textsuperscript{$\ast$} & +4.69 & 0.00\textsuperscript{$\ast$} & \textbf{+8.37} & 0.00\textsuperscript{$\ast$} & +4.01 & +0.91 & -0.53 \\
\midrule
\multicolumn{3}{l}{Macro mean} & +5.20 & +3.32 & +6.61 & 0.00 & +5.54 & +4.38 & \textbf{+8.09} & +6.19 & -0.80 \\
\multicolumn{3}{l}{Accepted edits} & 4/8 & 3/8 & 5/8 & 0/8 & 4/8 & 3/8 & \textbf{6/8} & \multicolumn{2}{c}{} \\
\bottomrule
\end{tabular*}
\end{table*}

\paragraph{Corruption study}
We evaluate ResNet-20~\cite{resnet} and ViT-Tiny/4~\cite{vit} on CIFAR10,
and PointNet++~\cite{pointnet2}, PointTransformer~\cite{pointtransformer},
and PointMamba~\cite{pointmamba} on ModelNet40 and ScanObjectNN OBJ\_BG.
The resulting 36 conditions span six image corruptions and four point-cloud
corruption families. We use five labeled support and five target-validation
samples per class, with 20 validation samples per class in the held-out
CIFAR10 study. Distillation uses paired clean support references. The
clean screening set lies outside fitting support and can contain clean
counterparts of target-validation examples. Earlier corruption query outcomes
informed the choice of the 11 conditions marked $\dagger$ and their expanded
settings. For the audited rerun, we fixed the settings and portfolios before
fitting and used only validation and source screening to select candidates
and strengths before query evaluation. The expanded settings use a finer,
18-value strength grid.
Nine admit candidates with the base model's validation correct count if NLL
decreases. The other two require a strict increase and fit the three
programs at $\lambda\in\{1,3,10,30\}$. Both planners share each condition's
settings and source gate.

\paragraph{Cross-domain study}
We transfer ImageNet-1K models to ImageNet-R~\cite{imagenetr} with ResNet-50
and ViT-B/16, and ModelNet-10 models to ShapeNet-10 or ScanNet-10~\cite{pointdan}
with PointNet++, PointTransformer, and PointMamba. Each of the eight settings
has five labeled support and five validation samples per class. Unpaired
source anchors serve as fitting references and screening examples. A separate
source query set measures final retention. We froze the original AtlasEdit
and control selections before opening target queries. We specified the
external-baseline extension after those queries opened and froze its
selections before extension-query inference.

\paragraph{Matched execution and comparisons}
Planner comparisons match the checkpoint, data split, coordinate budget
(approximately 1\% of the backbone), solver, and validation selector. By
default, sparse fits use six support epochs at learning rate $3\times10^{-4}$
with $\lambda=1$.
In Table~\ref{tab:cross-domain-confirmation}, all methods share the data,
strength grid, and deployment rule in Sec.~\ref{sec:patch-selection}.
AtlasEdit screens three programs per condition, and each external baseline
screens one frozen configuration. LoRA and DoRA use rank 4, FourierFT and S$^2$FT
use a 1\% real-scalar spectral budget, and Sparse Optimization (SO) uses its
published sparse-moment settings. OA is overall accuracy and mAcc is
mean per-class accuracy. Paired intervals bootstrap query examples within
each setting for the selected models.

\subsection{Adaptation Gains and Coverage}
\label{sec:cross-domain-confirmation}

\paragraph{Comparison with existing methods}
Across the eight transfers in Table~\ref{tab:cross-domain-confirmation},
AtlasEdit gains 8.09 pp in mean target OA, 1.48 pp above FourierFT, the
strongest evaluated baseline on this measure. AtlasEdit deploys edits in
six settings, compared with five for FourierFT and at most four for each
other baseline. On ScanNet-10 with PointTransformer, AtlasEdit gains 3.73 pp,
2.03 pp above the best baseline in that setting. Across all eight settings,
AtlasEdit gains 6.19 pp in mean target mAcc and has a mean independent
source-query change of $-0.80$ pp.

\begin{table*}[!t]
\centering
\scriptsize
\setlength{\tabcolsep}{2.65pt}
\renewcommand{\arraystretch}{1.00}
\caption{
\textbf{Cross-modal sparse adaptation at an approximately 1\% coordinate budget.}
OA and mAcc are percentages. Changes and paired 95\% CIs are in pp.
OA and mAcc coincide on the class-balanced CIFAR10 query sets.
Clean-query $\Delta$OA reports retention. Fit time measures selected-candidate
optimization under concurrent GPU load. $\dagger$ marks expanded selection
settings. $\ddagger$ marks selection of the shared global-gradient candidate.
}
\label{tab:crossmodal}
\begin{tabular*}{\textwidth}{@{\extracolsep{\fill}}lllrrccrrcrr@{}}
\toprule
\multicolumn{3}{c}{Evaluation setting}
& \multicolumn{4}{c}{Target OA (\%)}
& \multicolumn{3}{c}{Target mAcc (\%)}
& \multirow{2}{*}{\shortstack{Clean-query\\$\Delta$OA (pp)}}
& \multirow{2}{*}{\shortstack{Fit time\\(s)}} \\
\cmidrule(lr){1-3}\cmidrule(lr){4-7}\cmidrule(lr){8-10}
Dataset & Backbone & Shift
& Before & After & {$\Delta$ (pp)} & {95\% CI}
& Before & After & {$\Delta$ (pp)} & \\
\midrule
\MainCrossModalRows
\bottomrule
\end{tabular*}
\par\smallskip
\begin{minipage}{\textwidth}
\footnotesize
All 36 conditions have positive target OA point estimates over the base model,
with 25 default and 11 expanded settings.
\end{minipage}
\end{table*}

\paragraph{Corruption breadth}
In Table~\ref{tab:crossmodal}, gains over the base model vary with corruption
and architecture. PointNet++/ModelNet40 ranges
from +5.37 pp for missing points to +29.26 pp for pose/noise, with +11.99 pp
for scale distortion (the calibration condition). With missing points,
PointMamba/ScanObjectNN gains 11.83 pp on target and loses 3.94 pp on the
clean query, illustrating the adaptation--retention tradeoff.
On class-balanced CIFAR queries, OA and mAcc coincide; on point clouds, their
joint reporting shows how gains distribute across classes.

\subsection{Regional Planning Ablations}
\label{sec:regional-planning}

We ablate language-based program construction with Equal-DSL, a numerical
control in the same regional quota--ranker space. Both arms share the edit
budget, solver, validation selector, and source gate. For corruptions
(Table~\ref{tab:equal}), the control uses capacity-based, Atlas-based, or
seeded structured allocations. In Table~\ref{tab:cross-domain-controls}, its three
programs pair capacity-proportional quotas with GW or M and regional
GW-saliency quotas with G. The cross-domain study also tests global gradient
(G), global gradient--weight (GW), and head-only selection.

\begin{table*}[!tp]
\centering
\scriptsize
\setlength{\tabcolsep}{2.65pt}
\renewcommand{\arraystretch}{0.95}
\caption{
\textbf{Program-construction ablation across 36 corruptions.}
Equal-DSL is the matched numerical control. Target and clean-query changes
are $\Delta$OA (pp). The final columns report AtlasEdit minus the control
on target $\Delta$OA and the paired 95\% CI.
$\dagger$ marks eleven conditions with expanded selection settings.
$\ddagger$ marks selection of the shared global-gradient candidate by
the AtlasEdit workflow.
}
\label{tab:equal}
\begin{tabular*}{\textwidth}{@{\extracolsep{\fill}}lllrrrrrl@{}}
\MainFullTableTwoRows
\end{tabular*}
\par\smallskip
\begin{minipage}{\textwidth}
\scriptsize
$0.00^{\ast}$ denotes a validation-selected base-model fallback ($\alpha=0$),
with zero target and clean-query changes. Unmarked method-level zeros denote
no net change after editing. Zero differences denote equal target gains.
Intervals use paired query examples from the saved selected models. AtlasEdit
has higher, equal, and lower target-gain point estimates in 15, nine, and 12 conditions. Both
workflows deploy edits in all nine equal-gain cases.
\end{minipage}
\end{table*}

\begin{table*}[!tp]
\centering
\scriptsize
\setlength{\tabcolsep}{3.0pt}
\renewcommand{\arraystretch}{1.04}
\caption{\textbf{Cross-domain ablations of planning and coordinate selection.}
All columns report target $\Delta$OA (pp) with the same checkpoint, labeled
support, loss, solver, validation selector, and source-retention screening.
AtlasEdit, Equal-DSL, G, and GW share the editable-coordinate budget. Equal-DSL
uses a three-program numerical portfolio in the same regional quota--ranker
space. G and GW use global gradient and gradient--weight ranking, respectively.
Head edits all parameters in the designated head region at its native size.
Bold marks the largest gain in each nontrivial row. $0.00^{\ast}$ denotes a
validation-selected base-model fallback.}
\label{tab:cross-domain-controls}
\begin{tabular*}{\textwidth}{@{\extracolsep{\fill}}lllrrrrr@{}}
\toprule
\multicolumn{3}{c}{Transfer setting} &
\multicolumn{5}{c}{Target $\Delta$OA (pp)} \\
\cmidrule(lr){1-3}\cmidrule(lr){4-8}
Source domain & Target domain & Backbone & Equal-DSL & G & GW & Head & AtlasEdit \\
\midrule
\multirow{2}{*}{ImageNet-1K}
 & ImageNet-R & ResNet-50 & \textbf{+16.50} & +10.25 & +10.14 & +14.24 & +10.11 \\
 & ImageNet-R & ViT-B/16  & +18.01 & +14.82 & +8.48 & +12.04 & \textbf{+24.90} \\
\midrule
\multirow{6}{*}{ModelNet-10}
 & ShapeNet-10 & PointNet++       & 0.00\textsuperscript{$\ast$} & 0.00\textsuperscript{$\ast$} & 0.00\textsuperscript{$\ast$} & \textbf{+5.50} & 0.00\textsuperscript{$\ast$} \\
 & ShapeNet-10 & PointTransformer & 0.00\textsuperscript{$\ast$} & 0.00\textsuperscript{$\ast$} & 0.00\textsuperscript{$\ast$} & 0.00\textsuperscript{$\ast$} & \textbf{+13.08} \\
 & ShapeNet-10 & PointMamba       & +5.02 & 0.00\textsuperscript{$\ast$} & 0.00\textsuperscript{$\ast$} & +6.50 & \textbf{+8.91} \\
 & ScanNet-10 & PointNet++        & 0.00\textsuperscript{$\ast$} & 0.00\textsuperscript{$\ast$} & 0.00\textsuperscript{$\ast$} & 0.00\textsuperscript{$\ast$} & 0.00\textsuperscript{$\ast$} \\
 & ScanNet-10 & PointTransformer  & +2.60 & +1.98 & +3.28 & +0.45 & \textbf{+3.73} \\
 & ScanNet-10 & PointMamba        & \textbf{+12.44} & +5.48 & +1.87 & 0.00\textsuperscript{$\ast$} & +4.01 \\
\midrule
\multicolumn{3}{l}{Macro mean} & +6.82 & +4.07 & +2.97 & +4.84 & \textbf{+8.09} \\
\bottomrule
\end{tabular*}
\par\smallskip
\begin{minipage}{\textwidth}
\footnotesize
Against the numerical control, AtlasEdit's target contrasts are positive in
four settings, zero in two, and negative in two, with a mean of +1.27 pp
(paired 95\% CI [0.96, 1.59]).
\end{minipage}
\end{table*}

\subsection{From a Regional Program to Prediction Repair}
\label{sec:process-bridge}
\label{sec:planner-input}

\begin{figure*}[!t]
\centering
\includegraphics[width=0.97\textwidth]{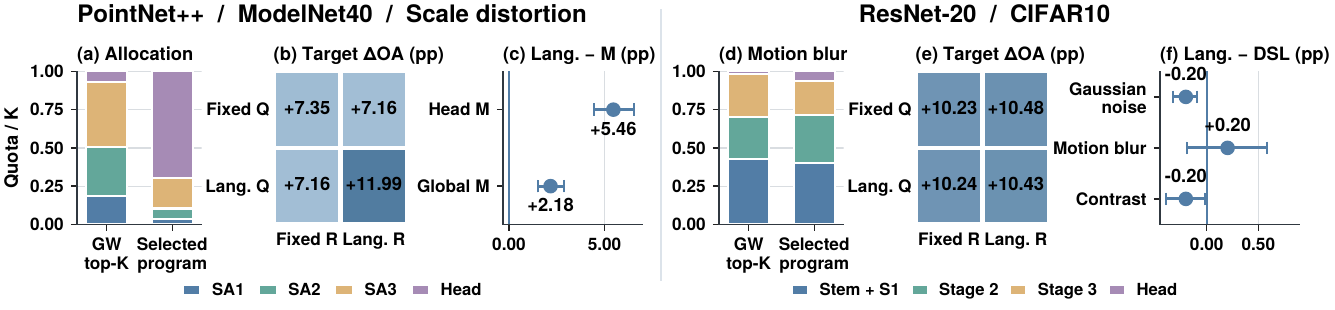}
\caption{
\textbf{Interventions on regional quotas and within-region rankers.}
(a--c) PointNet++ mechanism study on ModelNet40 scale distortion.
(d--f) ResNet-20 CIFAR10 rerun underlying Table~\ref{tab:equal}.
(a,d) Compare the Weight Atlas global GW top-$K$ counts with the selected
quotas. In (b,e), rows vary quotas and columns vary rankers.
Fixed quotas are capacity-proportional, and fixed rankers use GW.
(c) Compares the language program with post-hoc magnitude controls.
(d,e) Use motion blur. (f) Reports target gain differences against the
matched numerical control for three corruptions.
Gains and differences are in pp. Error bars show paired 95\% intervals.
}
\label{fig:calibration-mechanism}
\end{figure*}

\begin{figure*}[!b]
\centering
\includegraphics[width=\textwidth]{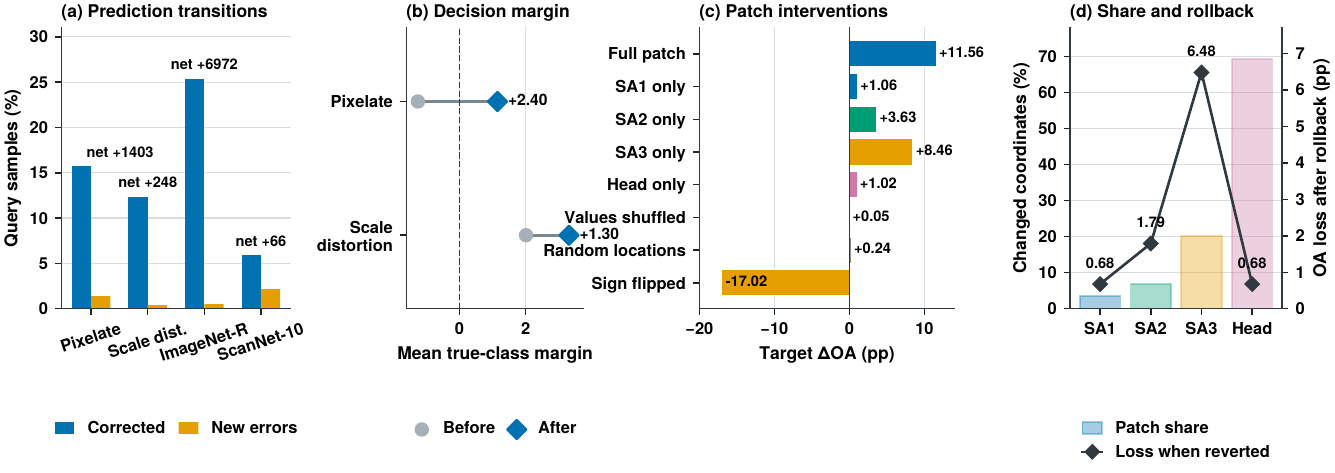}
\caption{\textbf{From a sparse patch to corrected predictions.}
(a) Fractions of target-query examples corrected by AtlasEdit or newly made
incorrect, with net corrected counts. Pixelate uses ResNet-20, scale distortion
uses PointNet++, ImageNet-R uses ViT-B/16, and ScanNet-10 uses PointTransformer.
(b) Mean true-class logit margin before and after editing for
the two conditions with saved logits. (c) Target OA changes from post-hoc
interventions on the frozen PointNet++ scale-distortion patch. Region-only rows
retain updates from one region. The last three controls preserve update scale
or regional counts while changing values, locations, or direction.
(d) Share of changed coordinates and OA lost when each region is reverted from
the full patch.}
\label{fig:mechanism-explanation}
\end{figure*}

We use the ModelNet40/PointNet++ scale-distortion condition to trace an editing
proposal through fitting, validation, and prediction repair.
Figure~\ref{fig:calibration-mechanism} tests changes to the program before
fitting. Figure~\ref{fig:mechanism-explanation} tests changes to the selected
patch after fitting.

\paragraph{Fitting and selecting the program}
Before fitting, the planner proposed three candidates. The candidate later
selected by validation, \texttt{readout\_magnitude}, proposed compensating
for scale distortion through normalization and the readout. Under the
common $K=14{,}752$ budget, it assigned SA1/SA2/SA3/head quotas
$(512,1024,2976,10240)$ and rankers $(\mathrm M,\mathrm{GW},\mathrm{GW},\mathrm M)$.
The shared solver learned update values at the compiled coordinates. At
the selected strength $\alpha=0.5$, validation correctness rose from 119/200
to 144/200 and the bootstrap upper bound on clean accuracy loss was 0.95 pp,
within the 1-pp gate. The selected patch gains 11.99 pp on target query with
a 0.29-pp clean loss.

In four exploratory tasks, omitting or mismatching the diagnostics yields
normalized quota distances of 8.46--59.67\% relative to full diagnostics.
Full diagnostics give higher target-query gain point estimates in three
of eight paired contrasts. The 95\% intervals are above zero in one, below
zero in five, and span zero in two. Each input condition uses a single
three-program planner call and reselects the program and strength.

\paragraph{Testing program decisions before fitting}
We replace the quotas, the rankers, or both, and rerun fitting with the
same compiler and solver. Each cell selects its own strength.
For scale distortion, switching both fields from the fixed baseline to the
language program adds 4.64 pp. The two-factor interaction is 5.03 pp
(95\% CI [4.06, 6.09]), the joint change relative to the sum of the two
single-field changes. The language program gains 2.18 pp over global
magnitude and 5.46 pp over head-only magnitude. On motion blur, the
complete program gains 10.43 pp and the
interaction is $-0.06$ pp (95\% CI [$-0.33$, 0.22]). In the other four settings,
interactions are zero or their intervals span zero.

\paragraph{Intervening on the learned patch}
\label{sec:mechanism-explanation}

We first compare predictions with and without each selected patch.
On ModelNet40 scale distortion, AtlasEdit corrects 255 previously wrong
predictions and breaks seven previously correct predictions, for 248 net
corrections. It retains 99.49\% of the base model's correct predictions and
raises the mean true-class margin by 1.30 ($95\%$ CI [1.22, 1.37]). CIFAR10
pixelate produces 1,532 corrections and 129 new errors, while the mean margin
moves from $-1.25$ to $1.15$. The original ImageNet-R/ViT-B/16 transfer yields
7,110 corrections and 138 new errors. On ScanNet-10, the PointTransformer
patch corrects 104 predictions and introduces 38 errors.

For the subsequent interventions on the frozen scale-distortion patch, we
hold fitting and selection fixed and evaluate every variant on the same
point-sampling stream. The full patch gains 11.56 pp in the fixed-sampling
intervention run and 11.99 pp in the original adaptation evaluation.
Applying only the SA1, SA2, SA3, or head updates gives gains of 1.06, 3.63,
8.46, and 1.02 pp, respectively. Reverting those regions from the full patch
removes 0.68, 1.79, 6.48, and 0.68 pp. SA3 has the largest reversion effect and
contains 20.17\% of the changed coordinates. The head contains 69.41\%
of the changes. The assigned budget and the reversion results quantify
complementary properties of the learned patch.

Shuffling learned values among selected coordinates within each region leaves
a 0.05-pp gain. Relocating the same number of values to random coordinates
under matched regional quotas leaves 0.24 pp, and reversing the update
direction reduces accuracy by 17.02 pp relative to the base model under the
same sampling.
The intact patch also increases the normalized feature-to-centroid margin from
0.117 to 0.136 while retaining target feature CKA of 0.981 to the base.
These interventions show how locations, values, and signs jointly affect
the predictions for this patch.

\begin{figure*}[!t]
\centering
\includegraphics[width=\textwidth]{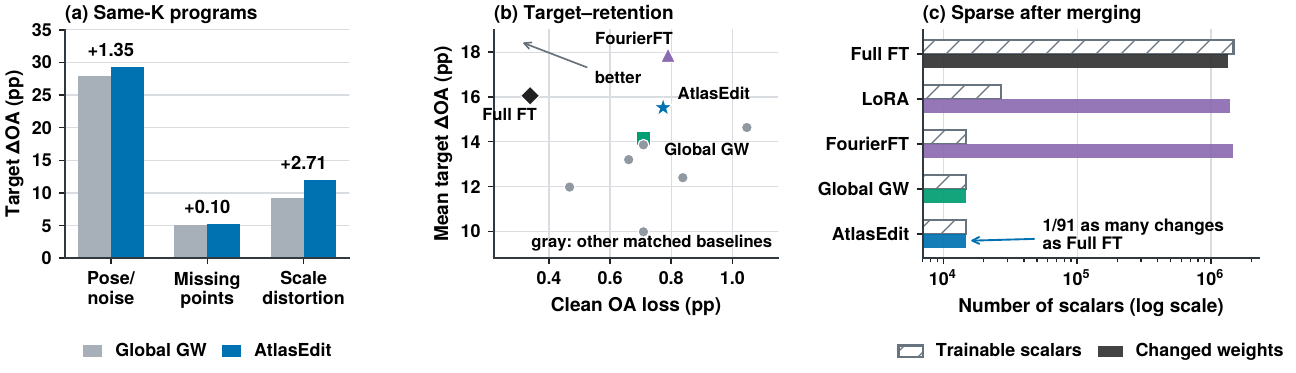}
\caption{\textbf{Sparse-edit tradeoffs in the PointNet++/ModelNet40 rerun.}
(a) Target gains at $K=14{,}752$, with AtlasEdit-minus-global-GW differences.
(b) Mean target gain versus clean-query OA loss across three shifts, in pp.
Gray points show other baselines. Values are point estimates.
(c) Trainable scalars and mean changed base weights after merging (log scale).
Selections were frozen before evaluation on reused query objects.
The audit covers the 90 candidate records from this rerun.}
\label{fig:pointnet-sparse-tradeoff}
\end{figure*}

\begin{table*}[!t]
\centering
\small
\setlength{\tabcolsep}{3pt}
\caption{\textbf{Configuration, update size, and adaptation cost.}
ResNet-20 on held-out CIFAR10 fog, pixelate, and elastic transform;
AtlasEdit uses $K=2{,}725$. Accuracy changes and paired 95\% CIs are in pp,
averaged over corruptions. Trainable scalars count the fitted coordinates or
coefficients. Changed weights count the base-model weights changed after
merging. Fit+select covers construction, fitting, and within-candidate
validation for three candidates. It excludes Atlas construction, language
planning, shared setup, final comparison, and query evaluation.}
\label{tab:baseline-main}
\begin{tabular*}{\textwidth}{@{\extracolsep{\fill}}llrrrrlr@{}}
\toprule
Method & Update configuration & \shortstack{Trainable\\scalars}
& \shortstack{Changed\\weights} & \shortstack{Fit+select\\(s)}
& \shortstack{Target\\$\Delta$OA} & 95\% CI & \shortstack{Clean\\$\Delta$OA}\\
\midrule
\MainConfirmationBaselineRows
\bottomrule
\end{tabular*}
\par\smallskip
\begin{minipage}{\textwidth}
\footnotesize
On these CIFAR10 corruptions, AtlasEdit gains 9.82 pp, global G gains
12.70 pp, and LoRA and DoRA gain 10.28 and 10.54 pp, respectively.
\end{minipage}
\end{table*}

\subsection{Patch Screening and Acceptance}
\label{sec:screening-outcomes}

The scale-distortion case follows one accepted patch. Across the eight original
cross-domain settings, we audit screening outcomes for AtlasEdit, the four
planning and selection controls, LoRA, and full fine-tuning.
The selector accepts updates in 31 of the 56 method--setting pairs. Of
the 25 base-model fallbacks, six have no strength with a strict target
validation gain. The other 19 have a candidate with a target validation
gain that fails the 1-pp source gate. In the separate ModelNet40/PointMamba
pose/noise condition (Table~\ref{tab:equal}), the numerical control retains
the base model because every edit that improves target validation accuracy
fails the source gate. In the ResNet-20 Gaussian-noise rerun,
one eligible alternative gains 11.22 pp on query versus 4.70 pp for
the selected candidate, whose validation correctness is higher
(18/50 versus 17/50).

\paragraph{Budget and regularization}
We vary the coordinate budget and the retention objective to examine how
they affect the selected patch. At budgets of 0.1\%, 0.5\%, 1\%, and 2\%,
language programs and global G each fit three candidates with matched data,
epochs, loss, and selection. G has the higher target-gain point estimate at
all four pixelate budgets and three scale-distortion budgets. For scale
distortion, AtlasEdit gains most at 0.5\%, with smaller clean-query losses
at 1\% and 2\%.
Paired-clean KL with strength reselection raises the pixelate target gain
from 8.67 to 14.39 pp and changes the clean loss from 1.35 to 1.43 pp. It
reduces the clean loss from 1.11 to 0.82 pp on fog and from 1.46 to 1.17 pp
on elastic transform. Increasing the retention weight can also change
eligibility. For ModelNet40/PointTransformer added-outlier points, zero
programs pass at $\lambda=1$ and one passes at 3 or 10. At $\lambda=30$,
the selected validation count is 11 versus 8 for the base. For
ScanObjectNN/PointNet++ missing points, one program passes at $\lambda=30$
and raises validation correctness from 3 to 6 of 75. All programs fail the
gate on that task at $\lambda\in\{1,3,10\}$.

\paragraph{Cross-domain edit budget}
With splits, program recipes, solver, and screening fixed, ResNet-50 gains
9.84--10.62 pp across the four budgets in Table~\ref{tab:cross-domain-budget}.
Its 9.84-pp gain at 0.5\% is close to 10.11 pp at the default 1\%.
PointTransformer gains 33.51 pp at 2\% and loses 6.48 pp on the independent
source query.

\par\smallskip
\noindent\begin{minipage}{\columnwidth}
\centering
\scriptsize
\setlength{\tabcolsep}{5pt}
\renewcommand{\arraystretch}{1.08}
\captionof{table}{\textbf{AtlasEdit across four cross-domain edit budgets.}
$K$ is the number of editable weights. Target and independent source values
are query $\Delta$OA (pp). The 1\% row uses the selected patches from
Table~\ref{tab:cross-domain-confirmation}.}
\label{tab:cross-domain-budget}
\begin{tabular}{@{}lrrr@{\hspace{16pt}}rrr@{}}
\toprule
& \multicolumn{3}{c}{\shortstack{\textbf{ImageNet-R}\\ResNet-50}} &
\multicolumn{3}{c}{\shortstack{\textbf{ShapeNet-10}\\PointTransformer}} \\
\cmidrule(lr){2-4}\cmidrule(lr){5-7}
\textbf{Budget} & $\boldsymbol{K}$ & \textbf{Target} & \textbf{Source}
& $\boldsymbol{K}$ & \textbf{Target} & \textbf{Source} \\
\midrule
0.5\% & 127,785 & +9.84 & +0.03 & 24,575 & +10.35 & -2.78 \\
1.0\% & 255,570 & +10.11 & -0.19 & 49,150 & +13.08 & -2.25 \\
1.5\% & 383,355 & +10.62 & -0.16 & 73,725 & +16.13 & -1.98 \\
2.0\% & 511,141 & +10.35 & +0.09 & 98,301 & +33.51 & -6.48 \\
\bottomrule
\end{tabular}
\end{minipage}
\par\smallskip

At the default budget, we form three new support and validation splits per
transfer. AtlasEdit deploys patches in five of the six trials, each with a
positive target-query OA change. The individual outcomes are retained in the
audit ledger.

\paragraph{Planner portability on a held-out target}
We fixed the protocol before fitting and evaluation for a separate
ImageNet-1K$\rightarrow$ImageNet-A~\cite{imageneta} transfer with ResNet-50.
Target predictions are restricted to a deterministic 50-class subset.
Three disjoint draws each use five support and five validation images per
class and share one target query set. GPT-6 and DeepSeek-R1-Distill-Qwen-7B
each proposed three candidates per draw with a shared 1\% budget, solver,
selector, and source gate. Table~\ref{tab:planner-portability} reports query
results for the candidates selected before query evaluation.

\par\smallskip
\noindent\begin{minipage}{\columnwidth}
\centering
\footnotesize
\setlength{\tabcolsep}{3pt}
\renewcommand{\arraystretch}{1.10}
\captionof{table}{\textbf{Planner portability on held-out ImageNet-A.}
Source accuracy uses an independent query set.}
\label{tab:planner-portability}
\begin{tabular*}{\columnwidth}{@{\extracolsep{\fill}}l
  *{4}{S[mode=text,table-format=+2.2,table-column-width=0.18\columnwidth]}@{}}
\toprule
& \multicolumn{2}{c}{\textbf{Target $\Delta$OA (pp)}}
& \multicolumn{2}{c}{\textbf{Source $\Delta$OA (pp)}} \\
\cmidrule(lr){2-3}\cmidrule(lr){4-5}
\textbf{Draw} & {\textbf{GPT-6}} & {\textbf{DeepSeek-7B}}
& {\textbf{GPT-6}} & {\textbf{DeepSeek-7B}} \\
\midrule
1 & +12.59 & +13.11 & -0.21 & -0.36 \\
2 & +13.27 & +6.40 & -0.64 & -0.16 \\
3 & +7.86 & +10.67 & +0.06 & -0.49 \\
\midrule
\textbf{Mean} & +11.24 & +10.06 & -0.26 & -0.34 \\
\bottomrule
\end{tabular*}
\par\smallskip
\raggedright
Both planners pass screening and improve target OA in 3/3 draws.
\end{minipage}
\par\smallskip

\subsection{Update Footprint and Deployment Cost}
\label{sec:deployment-cost}

An accepted AtlasEdit patch stores indices and replacement weights. The
adapted model retains its inference graph and runs without the language model.
The following comparisons measure the update footprint, the cost of fitting
and screening, and the cost of applying an accepted patch to a resident model.

\paragraph{Footprint and adaptation cost}
On the three held-out CIFAR10 corruptions in Table~\ref{tab:baseline-main},
AtlasEdit gains 9.82 pp on average, 3.56 pp above full fine-tuning, and
changes 2{,}725 base weights versus 181{,}419. Its patch changes about 1\%
as many base weights as LoRA, DoRA, or FourierFT after merging. On
PointNet++ (Fig.~\ref{fig:pointnet-sparse-tradeoff}), AtlasEdit achieves a
15.52-pp mean gain, within 0.53 pp of full fine-tuning, with approximately
$1/91$ as many changed weights.

Fitting the three PointNet++ candidates takes 99.31 s for AtlasEdit and
74.92 s for full fine-tuning. Within-candidate strength selection adds
218.66 s and 164.45 s, respectively. These times exclude planning and shared
setup. Across the eight cross-domain settings, accepted AtlasEdit patches
change 49,150--865,677 coordinates and occupy 0.40--6.94 MB. The adaptation
runs take 38.23--769.71 s and use 0.56--4.89 GiB of peak allocated memory
under concurrent GPU load.

\paragraph{Applying a frozen update}
Table~\ref{tab:atlas-deployment-profile} measures loading and applying or
merging a selected artifact into a GPU-resident PointTransformer on
ModelNet-10$\rightarrow$ScanNet-10. AtlasEdit gains 3.73 pp and loads and
applies its 385.80-KiB patch in a median of 8.80 ms. FourierFT, LoRA,
S$^2$FT, and full fine-tuning take 55.6, 63.4, 110.6, and 162.3 times as long,
respectively. Across all six outputs, median inference latencies differ
by less than 0.03 ms per sample. Reconstructed weights match the selected
endpoints with a maximum absolute error of $5.96\times10^{-8}$.

\noindent\begin{minipage}{\columnwidth}
\captionof{table}{Deployment from a resident PointTransformer base model on
ModelNet-10$\rightarrow$ScanNet-10. Deployment times include loading and applying
or merging a frozen artifact. Results use 20 warm-cache trials on one RTX~4090.
Inference uses batch size eight. SO leaves validation accuracy unchanged and
retains the resident base model ($\alpha=0$) without loading an artifact.}
\label{tab:atlas-deployment-profile}
\centering
\scriptsize
\setlength{\tabcolsep}{2.0pt}
\begin{tabular}{@{}lrrrrr@{}}
\toprule
\textbf{Method} & \textbf{Target} & \textbf{Artifact size}
& \multicolumn{2}{c}{\textbf{Patch deployment (ms)}} & \textbf{Infer} \\
& \textbf{$\Delta$OA (pp)} & \textbf{(KiB)} & \textbf{Median} & \textbf{P95}
& \textbf{(ms/sample)} \\
\midrule
Full fine-tuning & +1.70 & 19,520.05 & 1,428.64 & 1,440.59 & 24.25 \\
LoRA-r4~\cite{lora} & +0.23 & 667.96 & 557.85 & 567.96 & 24.26 \\
FourierFT~\cite{fourierft} & +1.07 & 473.81 & 489.59 & 492.10 & 24.28 \\
SO~\cite{so2025} (fallback) & 0.00 & -- & -- & -- & 24.26 \\
S$^2$FT~\cite{s2ft2026} & +1.07 & 819.52 & 973.59 & 982.35 & 24.26 \\
\textbf{AtlasEdit} & \textbf{+3.73} & \textbf{385.80} & \textbf{8.80} & \textbf{11.21} & 24.28 \\
\bottomrule
\end{tabular}
\end{minipage}

\section{Conclusion}

AtlasEdit makes language-based adaptation hypotheses executable as regional
quota--ranker programs. The Weight Atlas grounds proposals in model
diagnostics, and a numerical solver fits sparse patches that validation and
source screening can test before deployment. The selected patches improve
target OA point estimates across all 36 corruption conditions. Across eight
cross-domain transfers, the mean target gain is 8.09 percentage points,
compared with 6.61 for FourierFT, the strongest evaluated baseline on this
measure. In one synthetic-to-real transfer, AtlasEdit deploys its patch
$56$--$162\times$ faster than four baselines with accepted updates on the same
GPU-resident model. Interventions on the program and patch show how
regional allocation, coordinate selection, and learned updates affect
prediction repair. Once deployed, the adapted model runs independently of
the language planner.

\bibliographystyle{IEEEtran}
\bibliography{main}
\end{document}